\documentclass[11pt,letterpaper]{article}
\usepackage[T1]{fontenc}
\usepackage{lmodern,amsmath,amssymb,graphicx,booktabs,microtype}
\usepackage[margin=0.88in,top=0.78in,bottom=0.85in]{geometry}
\usepackage[font=small,labelfont=bf]{caption}
\usepackage[hidelinks]{hyperref}
\hypersetup{pdftitle={PheromoneLM: Causal Ridge Memory and Higher-Order Binding for Fixed-State Language Modeling},pdfauthor={Fu Xingcheng, Chen Xianjun, Li Zhihao}}
\newcommand{\norm}{\operatorname{norm}}
\newcommand{\tr}{\operatorname{tr}}
\title{\bfseries PheromoneLM: Causal Ridge Memory and Higher-Order Binding for Fixed-State Language Modeling}
\author{Fu Xingcheng\\[-1pt]{\small\texttt{fxc@wlhex.com}}\and Chen Xianjun\\[-1pt]{\small\texttt{xianjun.mx@gmail.com}}\and Li Zhihao\\[-1pt]{\small\texttt{lizhihao@holdingfuture.com}}}
\date{}
\begin{document}
\maketitle
\begin{abstract}
Can a language model recover a rare passkey after the tokens that carried it have left its local convolution window? PheromoneLM pairs a 16-layer causal convolutional backbone with matrix-valued associative memories. Online ridge regression discounts frequently written key directions, and a higher-order vector symbolic architecture binds ordered token pairs and triples into retrieval cues. The model has 89.56 million parameters and uses 3,265,540 bytes (3.11 MiB) of streaming state at batch size one, independent of sequence length. After a five-stage curriculum, it retrieves the passkey in all 30 Chinese and English test cases within the 1,024-token training window, up from 3 of 30 at the preceding checkpoint. At 2,048 tokens it succeeds at all three tested insertion depths in Chinese and at one of three in English. These small, depth-resolved probes reveal a language-dependent limit to extrapolation that the in-window aggregate conceals.
\end{abstract}

\section{Introduction}
A passkey can occur once and become relevant hundreds of tokens later. A decoder with full causal self-attention can revisit the key and value for each preceding position~\cite{attention}. A fixed-state decoder must decide what to preserve as the sequence arrives. Selective state-space models address this problem with input-dependent retention~\cite{mamba}. Work on linear attention also identifies associative recall as a practical constraint on the choice of memory and the local mixing window~\cite{based}.

The closest conceptual predecessor is the \emph{Local Pheromone Network} (LPN) of Fu, Chen, and Li~\cite{lpn}. Each synapse in LPN carries short- and long-lived traces that regulate local Hebbian updates. Its hybrid sliding model pairs a convolutional predictor with a separate local memory. On a synthetic long-context rule, the authors report accuracy of 0.08 for convolution alone and 1.00 for the additive hybrid (their Secs.~5.5 and 6.4). For language modeling, this raises the question of what the memory should store when the same cue appears in many contexts.

PheromoneLM retains the division between convolution and memory. It learns lexical projections during language-model training and accumulates key covariance and key--value associations during inference. The following sections describe what fits in the state, how a token can read it causally, and which passkeys the trained model recovered.

\clearpage
\section{Model and streaming state}
\begin{figure}[h!]
\centering\includegraphics[width=.90\linewidth]{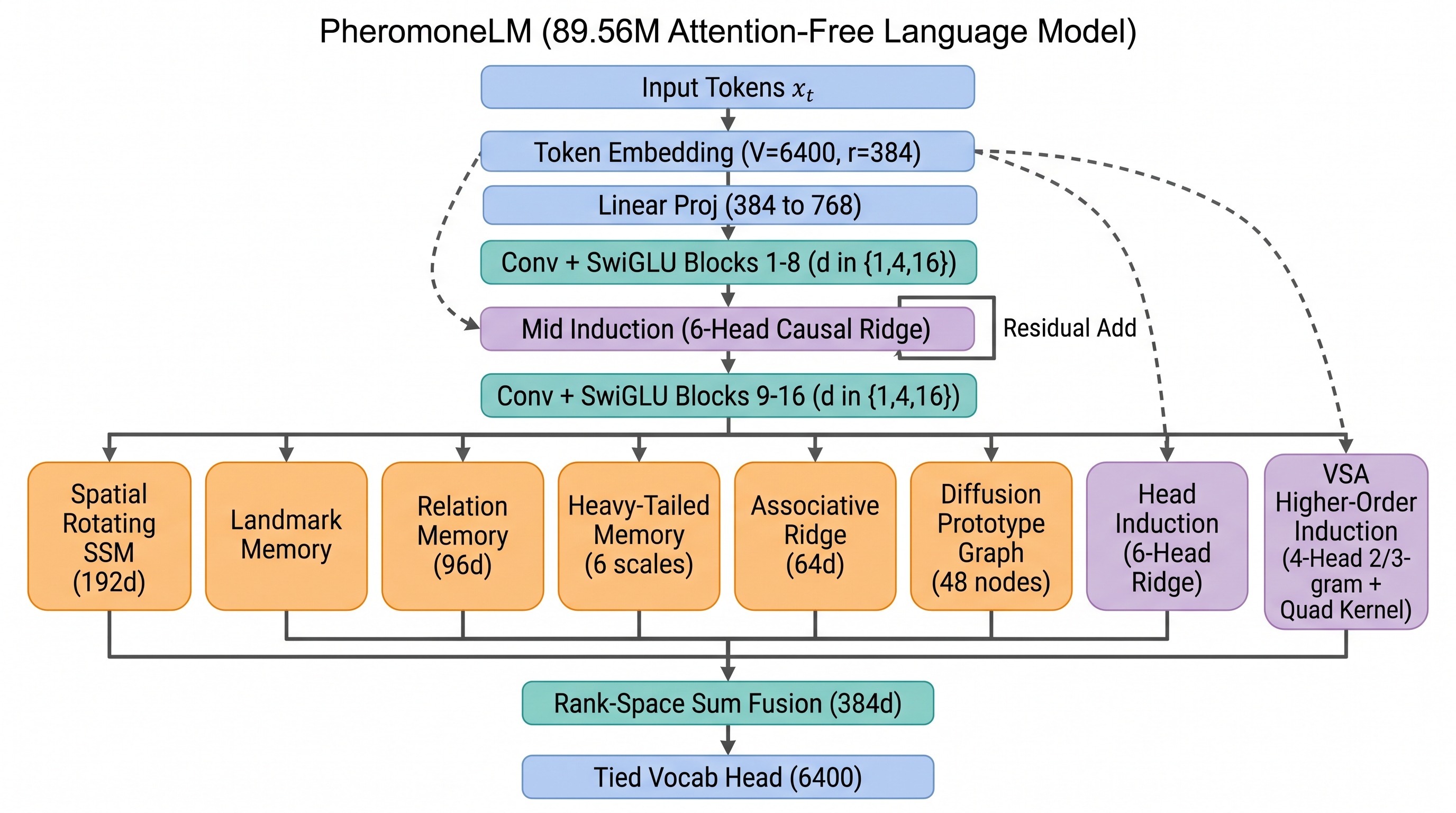}
\caption{Token path and memory reads. The dashed paths carry lexical embeddings to the induction heads, so their keys can depend on token identity as well as convolutional context.}\label{fig:arch}
\end{figure}

The vocabulary comprises 6,400 byte-level BPE tokens. Each token has a 384-dimensional embedding shared with the output classifier. A projection feeds 768 channels to the backbone. Each of its 16 blocks applies a width-three depthwise causal convolution with channel-group dilations 1, 4 and 16, followed by a residual bottleneck and a SwiGLU feed-forward layer of hidden width 1,920. A single block therefore looks back at most 32 positions. A six-head ridge module reads the representation after block eight. At the output, eight memory branches contribute to a sum in the 384-dimensional embedding space (Fig.~\ref{fig:arch}).
\begin{table}[h!]
\centering\small
\caption{Parameter and streaming-state inventory at batch size one. Convolution includes 1,622,016 bytes of histories and 147,456 bytes counted for kernel references.}\label{tab:state}
\begin{tabular}{@{}lrr@{}}\toprule
Component & Parameters & State (bytes)\\\midrule
Convolutional backbone & 80,302,080 & 1,769,472\\
Tied embedding, classifier and bias & 2,464,000 & 0\\
Mid-level / output ridge heads & 2,074,392 / 1,631,640 & 394,752 each\\
Higher-order induction & 1,259,920 & 542,976\\
Input/output projections and normalization & 591,360 & 0\\
Associative memory / diffusion graph & 180,361 / 131,332 & 115,204 / 36,864\\
Spatial, heavy-tailed, relation and landmark banks & 922,657 & 11,520\\\midrule
Total & 89,557,742 & 3,265,540\\\bottomrule
\end{tabular}
\end{table}

Table~\ref{tab:state} counts the per-sequence streaming representation under the model's accounting convention. The largest item is the convolution history. Weights, training activations, allocator overhead and temporary solver workspace fall outside this budget. Fixing head dimensions, history lengths and chunk size fixes the state size as the context grows.

\clearpage
\section{Causal associative memory}
\subsection{Which writes can a token read?}
For a write at position $t$, each ridge head pairs a gated predecessor key $a_t=\beta_t k_{t-1}$ with a value $v_t$. The key and query combine separate contextual projections with a shared lexical projection, followed by centering and length normalization. Let $G_n$ and $H_n$ denote the Gram and key--value matrices available at the \emph{start} of chunk $n$. After the chunk closes, its $C=16$ positions contribute
\begin{align}
 G_{n+1}&=\rho_n G_n+\sum_{t\in n}a_t a_t^\top,& H_{n+1}&=\rho_n H_n+\sum_{t\in n}a_t v_t^\top.\label{eq:update}
\end{align}
The retention $\rho_n$ depends on the chunk input. With key dimension $d_k$, the head solves in FP32 for the historical readout and combines it with the writes available through offset $s$ of the current chunk:
\begin{align}
 (G_n+\lambda_n I)W_n&=H_n, & \lambda_n&=\lambda\max\!\left(10^{-3},\tr(G_n)/d_k\right),\label{eq:solve}\\
 r_{n,s}&= W_n^\top q_{n,s}+\sum_{j=0}^{s}v_{n,j}(a_{n,j}^\top q_{n,s}). &&\label{eq:read}
\end{align}
Along a Gram eigenvector of eigenvalue $g$, the inverse in Eq.~\eqref{eq:solve} weights the cross-statistic by $1/(g+\lambda_n)$. Repeated writes in a common direction thus receive less weight per unit cross-statistic. The current chunk's full statistics become available to the next chunk only after the current chunk closes.
\begin{figure}[h!]
\centering\includegraphics[width=.89\linewidth]{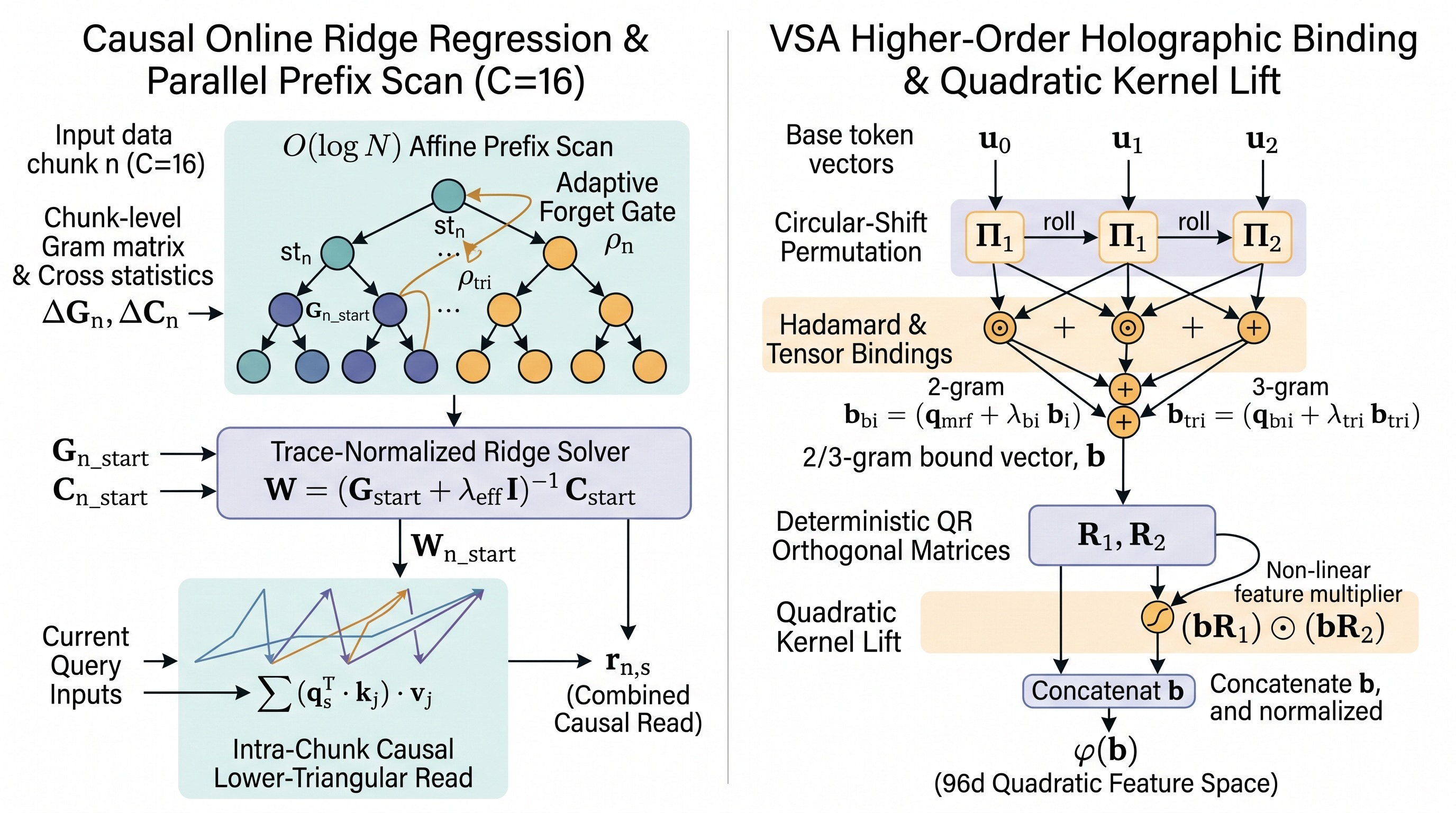}
\caption{Left, a chunk-start ridge read and the partial sum over the current chunk. Right, shifted token vectors form ordered cues and a fixed quadratic lift expands each cue to 96 coordinates.}\label{fig:ind}
\end{figure}

\paragraph{Parallel and streaming paths.} Each update in Eq.~\eqref{eq:update} is an affine map. Composing $(A_1,D_1)$ followed by $(A_2,D_2)$ gives $(A_2 A_1,A_2 D_1+D_2)$. An exclusive prefix scan supplies chunk-start statistics in $O(\log N)$ parallel depth and $O(N)$ work for $N$ chunks at fixed dimensions. Streaming instead buffers the current chunk and commits once every 16 tokens. The model report records 12 passing checks and numerical deviations below $10^{-5}$ between the parallel and streaming paths on the tested inputs.

\clearpage
\subsection{What distinguishes two similar token sequences?}
The four higher-order heads in Fig.~\ref{fig:ind} distinguish repeated BPE tokens by their neighbors. Two encode ordered pairs and two encode triples. Let $x=u_0$, $y=\Pi_1u_1$, $z=\Pi_2u_2$, where $\Pi_i$ shifts a vector cyclically by $i$ coordinates. For $d=48$ and $p=x+y+\sqrt d\,(x\odot y)$, the keys are
\begin{equation}
 b_2=\norm(p),\qquad b_3=\norm\!\left(p+0.7z+0.7\sqrt d\,(y\odot z)\right).
\end{equation}
For either key $b$, seeded QR factorization supplies two fixed orthogonal matrices per head. The lift $\phi(b)=\norm([b\,\Vert\,\norm((R_1^\top b)\odot(R_2^\top b))])$ combines 48 first-order and 48 interaction features. Its collision rate on shared token fragments remains to be measured.

\section{Training and retention}
Pretraining used 419.0M training and 4.2M validation tokens (Table~\ref{tab:train}). Stage~5 weighted final recall turns by $3.5\times$ and replayed 12.5\% Stage~2 Chinese dialogue. The length limit rose from 512 to 1,024 tokens after 30\% of steps. Figure~\ref{fig:half} shows the resulting retention half-lives.
\begin{table}[h!]
\centering\small\caption{Training on A100-PCIe-40GB GPUs. Best perplexities use stage-specific validation mixtures. Durations imply 6.05 GPU-hours. The training summary reports 6.80 GPU-hours.}\label{tab:train}
\begin{tabular}{@{}llrrrr@{}}\toprule
Stage & Main training signal & Steps & GPUs & Elapsed & Best PPL\\\midrule
1 & Next-token pretraining & 15,000 & 1 & 2.08 h & 10.86\\
2 & Short dialogue and memory & 14,000 & 1 & 1.85 h & 6.00\\
3 & Long dialogue and name recall & 2,400 & 1 & 22.1 min & 2.41\\
4 & Code, English and long memory & 4,500 & 1 & 54.2 min & 4.81\\
5 & Passkeys, overwrites and colloquial queries & 3,000 & 2 & 25.3 min & 1.86\\\bottomrule
\end{tabular}
\end{table}

\noindent\begin{minipage}{\linewidth}
\centering
\includegraphics[width=.96\linewidth]{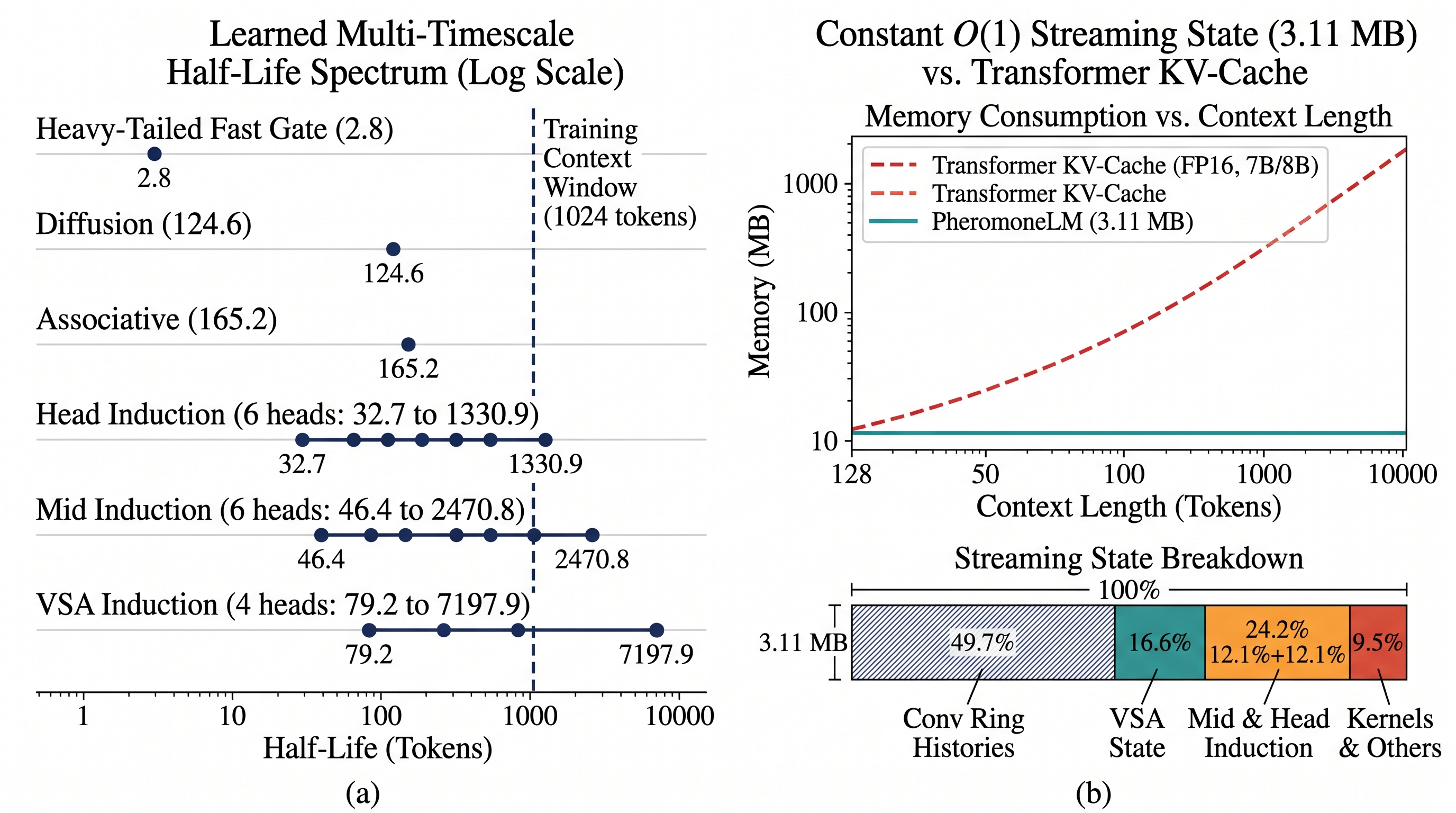}
\captionsetup{hypcap=false}\captionof{figure}{(a) Stage~5 retention half-lives range from 2.8 to 7,197.9 tokens. The dashed line marks the 1,024-token training window. (b) Schematic KV-cache growth and streaming-state allocation. Table~\ref{tab:state} gives the exact state size of 3,265,540 bytes (3.11 MiB, labeled MB in the artwork).}\label{fig:half}
\end{minipage}

\clearpage
\section{Evaluation}
\subsection{Passkey retrieval by length, language and depth}
\begin{figure}[h!]
\centering\includegraphics[width=.85\linewidth]{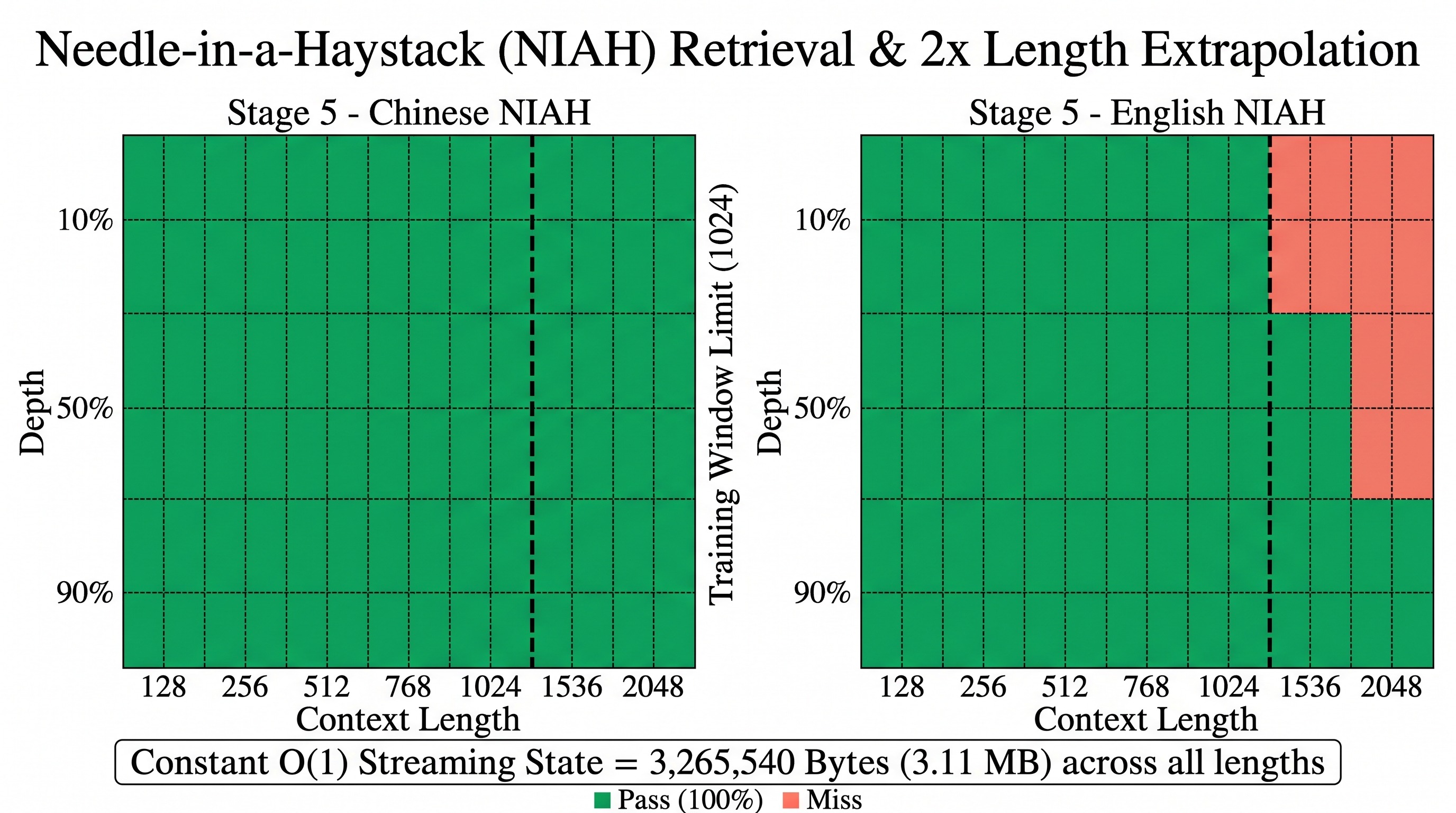}
\caption{Recorded Stage~5 retrieval outcomes. An English passkey at 10\% depth was missed at both extrapolation lengths. The 50\%-depth English key was also missed at 2,048 tokens. All tested Chinese keys were recovered. The state annotation in the original artwork uses MB for MiB.}\label{fig:recall}
\end{figure}

Each test inserts a passkey at 10\%, 50\% or 90\% of a Chinese or English context and scores the retrieved key. There is one recorded outcome for each language--length--depth combination. Within the training window, the five lengths are 128, 256, 512, 768 and 1,024 tokens. Stage~4 succeeded in 3/6 cases at 128 and 0/24 across the other four lengths. Stage~5 succeeded in 30/30. Figure~\ref{fig:recall} shows the outcome at every depth, including the two lengths beyond the training window.

At 1,536 and 2,048 tokens, Chinese retrieval was 3/3 at each length. English retrieval fell from 2/3 to 1/3, with only the latest insertion recovered at 2,048. Each extrapolation rate is based on three cases. Repeating the test with new keys and filler passages would help distinguish sensitivity to insertion depth from sensitivity to a particular prompt.

\subsection{General language tasks}
\begin{table}[h!]
\centering\small\caption{Reported zero-shot scores. The MMLU metrics differ between checkpoints. HumanEval and GSM8K use the Stage~4 checkpoint.}\label{tab:bench}
\begin{tabular}{@{}lrl l@{}}\toprule
Benchmark & Items & Stage 4 & Stage 5\\\midrule
C-Eval~\cite{ceval} & 1,346 & 27.04\% normalized acc. & 27.12\% normalized acc.\\
MMLU~\cite{mmlu} & 1,531 & 25.41\% normalized acc. & 25.54\% letter acc.\\
HumanEval~\cite{humaneval} & 164 & 1/164 pass@1 & ---\\
GSM8K~\cite{gsm} & 100 & 2/100 correct & ---\\\bottomrule
\end{tabular}
\end{table}

C-Eval and MMLU scores remain close to the nominal 25\% four-choice baseline. Table~\ref{tab:bench} also records limited code generation and arithmetic performance. 

\clearpage
\section{Discussion and limitations}
The distinction between retaining a signal and finding the correct value matters here. Some learned half-lives exceed the training window by several multiples, yet the earliest English keys fail at both extrapolation lengths. A useful next test would vary only the distance between write and query while holding the key, filler and tokenization fixed. Evaluating several seeds and newly sampled keys at each distance would give a measure of variation missing from the present grid.

The conceptual link to LPN~\cite{lpn} suggests a second test. LPN uses local synaptic traces, consolidation and replay to preserve associations under conflict. PheromoneLM instead writes gated sufficient statistics for a ridge readout within each sequence. A matched comparison could hold the convolutional branch, parameter budget and training data fixed while varying the memory update. Within PheromoneLM, separate ablations of ridge normalization, higher-order keys and recall-turn supervision would help attribute the 3/30 to 30/30 change. The two checkpoints share the same architecture and differ in training history.

The multi-turn examples also point to a capacity limit that a single-key probe misses. The final checkpoint recalled an updated warehouse code when queried individually, but sometimes lost the earlier of two keys requested in the same turn. Very short prompts could also elicit a generic assistant response. A multi-key evaluation should report overwrite accuracy and joint retrieval separately. Per-seed logs, checkpoint files and generation settings would support independent reproduction of these measurements.

\section{Conclusion}
PheromoneLM combines bounded convolution histories with covariance-aware associative reads and ordered token cues. Its 3.11 MiB streaming state accommodates both local histories and long-range writes. On the reported probes, that state supports exact recall throughout the training window. The first failures beyond it occur in English at the greatest write-to-query distances, providing a specific target for the next evaluation.

\begingroup\footnotesize
\AddToHookNext{env/thebibliography/begin}{\setlength{\parskip}{0pt}}
\AddToHookNext{cmd/bibitem/before}{\setlength{\itemsep}{2pt}}
\bibliographystyle{unsrt}
\bibliography{references}
\endgroup
\end{document}